\documentclass[letterpaper]{article} 
\usepackage{aaai2027}  
\usepackage[hyphens]{url}  
\usepackage{graphicx} 
\usepackage{natbib}  
\usepackage{caption} 
\usepackage{algorithm}
\usepackage{algorithmic}
\usepackage{amsmath}
\usepackage{multirow}
\usepackage{tabularx}
\usepackage{makecell}
\usepackage{amssymb}

\usepackage{placeins}
\usepackage{newfloat}
\usepackage{listings}
\DeclareCaptionStyle{ruled}{labelfont=normalfont,labelsep=colon,strut=off} 
\floatstyle{ruled}
\newfloat{listing}{tb}{lst}{}
\floatname{listing}{Listing}

\usepackage{booktabs}

\title{SceneFabric: Compiling Language into Executable Dynamic Scenes}

\author{
    Xiangjun Chen\textsuperscript{\rm 1,2},
    Peng Li\textsuperscript{\rm 3,4}\corresponding,
    Xinyang Ding\textsuperscript{\rm 1},
    Yan Huang\textsuperscript{\rm 2}\corresponding,
    Kexin Wang\textsuperscript{\rm 2},
    Guang Kou\textsuperscript{\rm 1,2}\corresponding
}

\affiliations{
    \textsuperscript{\rm 1}Shanghai Jiao Tong University\\
    \textsuperscript{\rm 2}Defense Innovation Institute\\
    \textsuperscript{\rm 3}Institute of Software, Chinese Academy of Sciences\\
    \textsuperscript{\rm 4}University of Chinese Academy of Sciences\\
    chenxiangjun@sjtu.edu.cn, lipeng@iscas.ac.cn, kg5188@163.com
}

\begin{document}

\maketitle


\begin{abstract}

Generating executable dynamic scenes from natural language is essential for simulation, interactive content creation, and embodied environments. Existing approaches produce dynamic scenes through animations, generated programs, or continuous spatiotemporal representations, where scene evolution is rarely formulated as an explicit executable abstraction. We present SceneFabric, a training-free framework that compiles natural language into Scene Evolution Programs (SEPs), an explicit executable representation of scene evolution. SEPs model scene entities, spatial and physical properties, semantic events, persistent states, state transitions, behavioral controllers, and terminal conditions. A hybrid logic--physics runtime executes SEPs by integrating symbolic reasoning with physical simulation through event lifting and action lowering, producing executable dynamic scenes together with structured execution traces. To enable systematic evaluation, we introduce SceneFabric-Bench, which provides executable scene specifications and trace-based metrics for object and rule alignment. Experiments demonstrate improved execution reliability over representative baselines and further reveal that visually plausible scenes frequently violate executable semantics, highlighting the importance of representing and evaluating scene evolution rather than visual dynamics alone.

\end{abstract}



\begin{figure}[t]
    \centering
    \includegraphics[width=\linewidth]{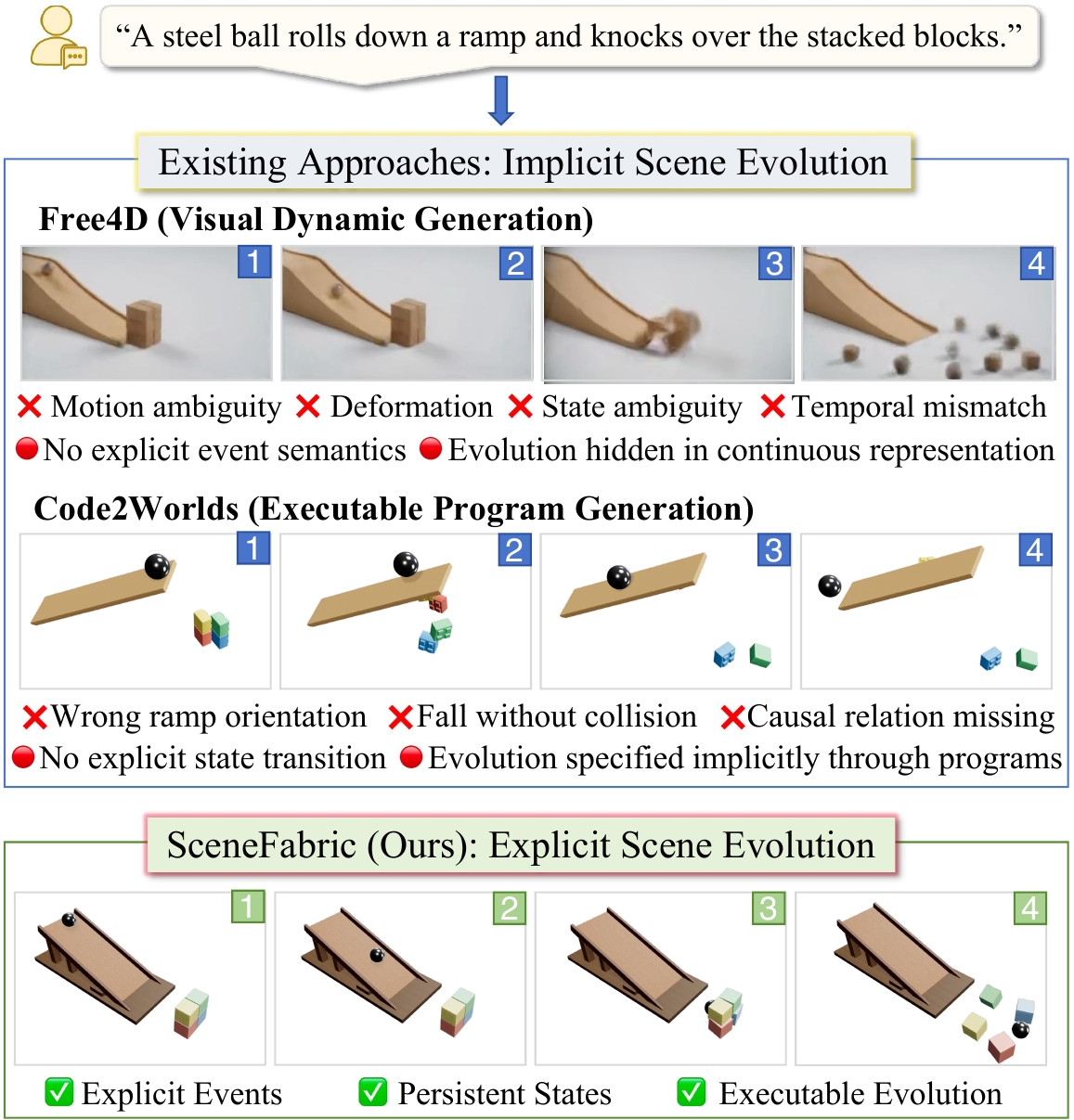}
    \caption{\textbf{Motivation.} Existing approaches implicitly encode scene evolution in visual representations or programs, without explicit events or state transitions. SceneFabric explicitly models events, persistent states, and verifiable transitions.}
    \label{fig:motivation}
\end{figure}

\section{Introduction}
\label{sec:intro}

Dynamic scenes are becoming fundamental building blocks for simulation, interactive content creation, digital twins, and embodied environments~\cite{wen20253d,kong20253d,lee2025dynscene}. Unlike static scenes, dynamic scenes evolve through semantic events, causal interactions, and physical processes, requiring not only realistic motion but also explicit, interpretable, and controllable scene evolution. Recent advances in large language models and generative models have substantially improved the ability to synthesize visually realistic dynamic content.

Existing approaches model dynamic scenes through several paradigms, including structured scene representations~\cite{zhang2025scenelanguage,zhang2026code2worlds}, dynamic scene reconstruction~\cite{pumarola2021dnerf,wu20244dgs}, and neural dynamic scene generation~\cite{bahmani20244dfy,bahmani2024tc4d,liang2026comp4d,liu2025free4d}. 
Despite these advances, existing methods primarily represent scene changes through scene programs, simulation scripts, trajectories, deformation fields, or continuous spatiotemporal representations, where the underlying scene evolution remains implicit. 
As illustrated in Figure~\ref{fig:motivation}, visual dynamic generation encodes motion in continuous representations, while code-based approaches encode dynamic behaviors implicitly in executable programs.
However, executable scene evolution requires substantially richer semantics, including object states, semantic events, temporal transitions, causal dependencies, and behavioral rules. 
These concepts are not explicitly represented as a unified executable abstraction, but remain distributed across different forms of representation. 
Consequently, scene evolution cannot be independently inspected, verified, edited, or reasoned about, making it difficult to determine whether a generated scene satisfies its intended behaviors.

We argue that these limitations stem from a common representational gap: scene evolution itself is not modeled as an explicit executable abstraction. Accordingly, our objective is not to improve the visual realism of generated dynamics, but to represent scene evolution itself as an explicit executable system. Executable dynamic scene generation is therefore fundamentally a representation problem. Instead of treating scene evolution as a by-product of motion generation, we advocate representing it as an explicit executable system in which scene states, semantic events, behavioral logic, and physical constraints are first-class concepts. Such a representation exposes scene evolution as an interpretable computational object while naturally supporting symbolic reasoning, execution verification, localized editing, and physically grounded interactions.

To realize this idea, we present \textbf{SceneFabric}, a training-free framework for executable dynamic scene generation from natural language. SceneFabric compiles natural language into \textbf{Scene Evolution Programs (SEPs)}, an explicit executable representation of scene evolution, and executes them through a hybrid logic--physics runtime that bridges symbolic reasoning with physical simulation. To systematically evaluate executable dynamic scene generation, we further introduce \textbf{SceneFabric-Bench}, a benchmark with trace-based automatic evaluation protocols for object alignment, rule alignment, and execution reliability. Extensive experiments demonstrate that SceneFabric consistently generates executable dynamic scenes with higher behavioral correctness and controllability than existing baselines while enabling interpretable execution and post-generation editing.

The contributions of this work are summarized as follows:

\begin{itemize}

\item We formulate language-driven dynamic scene generation as the problem of \emph{executable scene evolution}, introducing \textbf{Scene Evolution Programs (SEPs)} as an explicit executable representation that models scene states, semantic events, behavioral logic, and physical constraints.

\item We propose \textbf{SceneFabric}, a training-free framework that compiles natural language into Scene Evolution Programs and executes them through a hybrid logic--physics runtime, enabling controllable, interpretable, verifiable, and editable dynamic scene generation.

\item We introduce \textbf{SceneFabric-Bench}, a benchmark with trace-guided automatic evaluation protocols for executable dynamic scene generation, demonstrating a 39.2 percentage-point gain in complete execution success over the strongest baseline.

\end{itemize}

\section{Related Work}

\subsection{Visual Modeling of Dynamic Scenes}

Dynamic scene modeling has made remarkable progress in modeling time-varying geometry, appearance, and motion. Early reconstruction methods extend neural radiance fields with canonical spaces, deformation fields, scene flow, and temporally conditioned radiance fields for dynamic scene reconstruction~\cite{pumarola2021dnerf,park2021nerfies,park2021hypernerf,li2021nsff,li2022dynerf}. Subsequent work improves scalability through voxel representations, joint camera-pose optimization, and factorized spatiotemporal structures~\cite{fang2022tineuvox,cao2023hexplane,fridovichkeil2023kplanes,liu2023rodynrf,wang2023mixvoxels}. More recently, dynamic Gaussian representations achieve efficient reconstruction and rendering using temporally varying Gaussian primitives and explicit motion models~\cite{wu20244dgs,yang2024deformablegs,luiten2024dynamic3dgaussians,lin2024gaussianflow}.

Recent research has shifted from reconstruction to generation. Early methods synthesize 4D content from text using diffusion priors~\cite{singer2023textto4d,zheng2024dreamin4d}. Subsequent work improves generation quality through dynamic Gaussian representations, composed diffusion models, and image-conditioned generation~\cite{bahmani20244dfy,ling2024alignyourgaussians,zhao2024animate124,jiang2024consistent4d,yin20234dgen,xie2024sv4d,sun2025eg4d}. Other methods further improve controllability and physical plausibility via trajectory conditioning, physics-integrated representations, and compositional generation~\cite{bahmani2024tc4d,xie2024physgaussian,zhang2024physdreamer,liang2026comp4d}. Collectively, these methods generate visual dynamics from which semantic scene evolution must be inferred.

\subsection{Executable Representations of Dynamic Scenes}

Another line of research constructs scenes through structured descriptions, semantic layouts, scene graphs, and executable procedures. Recent language-guided systems translate text into structured 3D environments or executable graphics pipelines using large language models and semantic graph priors~\cite{feng2023layoutgpt,lin2024instructscene,yang2024holodeck,yang2024physcene}. These methods substantially improve static scene construction and editing but primarily focus on scene composition, asset placement, executable graphics pipelines, and spatial organization rather than temporal scene evolution~\cite{schult2024controlroom3d,sun20243dgpt,hu2024scenecraft,huang2024blenderalchemy,gu2025blendergym}.

Recent work further extends executable scene construction to dynamic world generation. GPT4Motion generates Blender programs that invoke physics simulation to produce coherent physical motion~\cite{lv2024gpt4motion}. The Scene Language represents scenes with programs, natural-language concepts, and learned embeddings for structured generation and editing of 3D and 4D content~\cite{zhang2025scenelanguage}. Code2Worlds formulates dynamic world generation as language-to-simulation-code generation with execution feedback, while SimWorlds employs a planner--coder--reviewer framework with deterministic runtime verification for dynamic Blender scene creation~\cite{zhang2026code2worlds,liu2026simworlds}. These methods substantially improve executable scene construction, yet scene evolution remains intertwined with programs, controllers, and simulation logic.

\begin{figure*}[t]
    \centering
    \includegraphics[width=\textwidth]{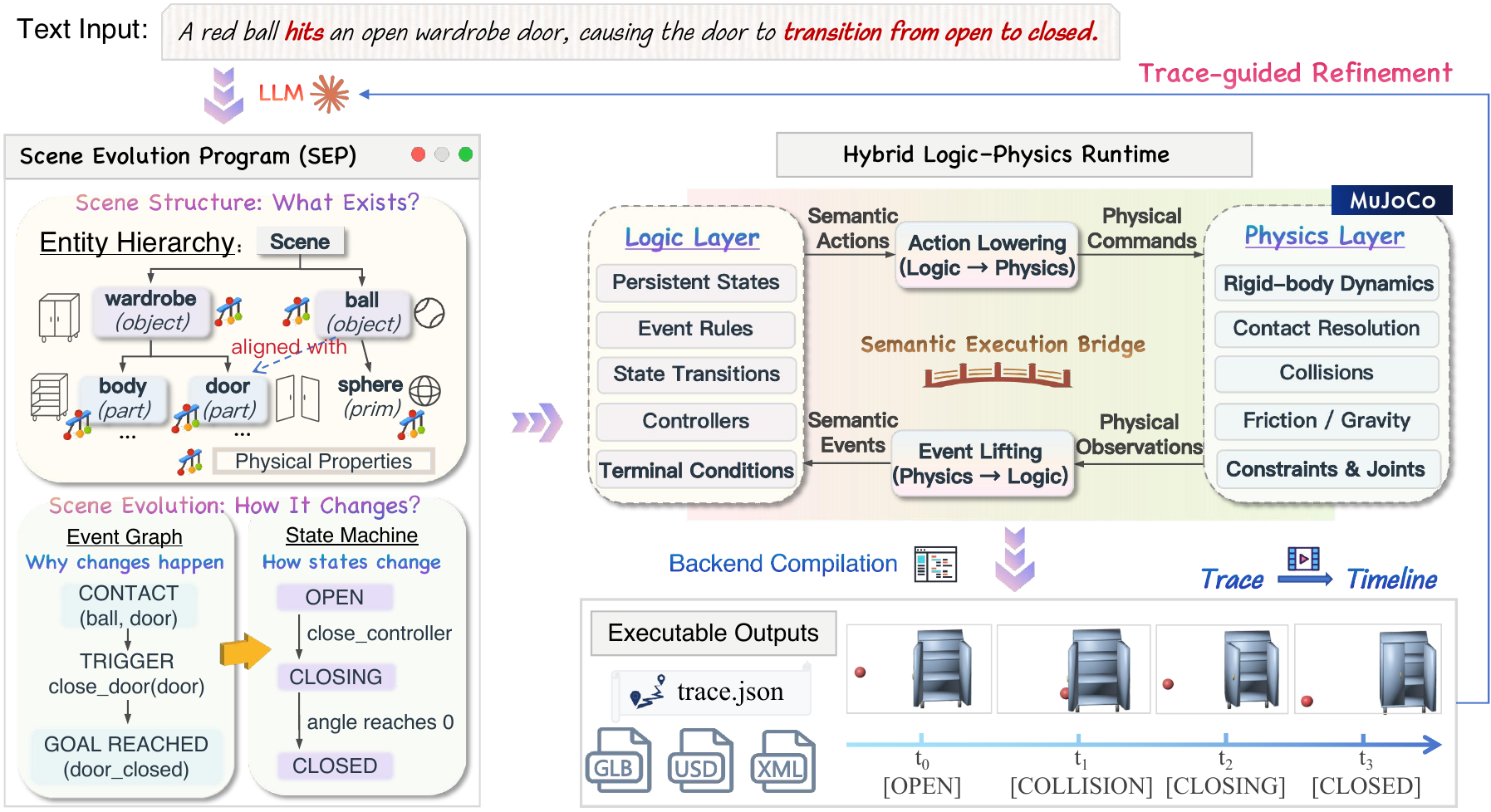}
    \caption{Overview of SceneFabric. Given a natural language description, SceneFabric compiles it into a Scene Evolution Program (SEP), executes it through a hybrid logic--physics runtime, and generates executable scenes together with structured execution traces. The execution traces are used by a trace-guided critic to refine the generated program.}
    \label{fig:scenefabric_overview}
\end{figure*}

Although visual modeling and executable representations approach dynamic scenes from different perspectives, they share the same limitation. Visual methods primarily model geometry, appearance, and motion, from which scene evolution must be inferred. Executable methods encode scene evolution within programs, controllers, and simulation logic, tightly coupling semantics with execution. Consequently, semantic concepts that characterize scene evolution---including object states, semantic events, temporal dependencies, causal relationships, and persistent behavioral rules---are not represented as an explicit layer for inspection, verification, and editing. This limitation motivates an explicit representation of scene evolution independent of both visual dynamics and executable implementations.

\section{Methodology}
\label{sec:method}

As illustrated in Figure~\ref{fig:scenefabric_overview}, SceneFabric consists of three components: (1) a Scene Evolution Program (SEP), which explicitly represents scene structure and scene evolution; (2) a Hybrid Logic--Physics Runtime, which executes the SEP through symbolic reasoning and physical simulation; and (3) backend compilation and execution tracing.

\subsection{Scene Evolution Program}
\label{sec:sep}

A Scene Evolution Program (SEP) is an explicit executable representation
of a dynamic scene. Rather than representing scene dynamics implicitly
through geometry, trajectories, or predefined animations, an SEP
explicitly specifies both \emph{what exists} in the scene and
\emph{how the scene evolves} during execution. Accordingly, we represent
an SEP as
\begin{equation}
    \mathcal{P} = (\mathcal{S}, \mathcal{E}),
    \label{eq:sep}
\end{equation}
where $\mathcal{S}$ denotes the scene structure and $\mathcal{E}$ denotes
the scene evolution. The former defines the persistent world
specification, whereas the latter defines the semantic processes that
govern scene evolution.

The scene structure specifies what exists through a four-level hierarchy of geometric primitives, reusable parts, objects, and object instances, together with their executable attributes. Primitives (e.g., planes, cubes, spheres, cylinders, and capsules) are composed into parts and objects, while objects serve as reusable templates that can be instantiated repeatedly. Each instance maintains an identifier and executable attributes, including pose, physical properties, and backend-specific runtime properties, enabling symbolic reasoning, physical execution, and execution tracing.

The scene evolution specifies how the scene changes
through an event graph and a collection of state machines. The event
graph defines when and why semantic processes are triggered by modeling
causal dependencies among events, behaviors, and execution goals. For
example, \texttt{CONTACT(ball, door)} may trigger
\texttt{close\_door(door)}, eventually producing
\texttt{GOAL\_REACHED(door\_closed)}. The state machines
describe how semantic states evolve. A door, for instance,
progresses through \texttt{OPEN} $\rightarrow$ \texttt{CLOSING}
$\rightarrow$ \texttt{CLOSED}, where entering the
\texttt{CLOSING} state activates a closing controller until target
configuration is reached. Together, the event graph determines when
semantic processes begin, while the state machines govern how they
evolve until completion. The current implementation focuses on object-centric dynamic scenes with rigid-body interactions, which are executed using MuJoCo as physics backend. A compilation example from natural language to a SEP is included in the Appendix.

\subsection{Hybrid Logic--Physics Runtime}

The compiled Scene Evolution Program (SEP) is executed by a hybrid runtime that combines symbolic reasoning with continuous physical simulation. Instead of representing scene evolution solely through physical trajectories, the runtime explicitly maintains both semantic and physical states throughout execution. At each simulation step, symbolic logic determines semantic state transitions and high-level actions, while the physics engine resolves continuous dynamics such as gravity, contact, and collisions. The two layers communicate through semantic event lifting and action lowering, forming a closed execution loop.

To support hybrid execution, the runtime maintains a runtime configuration
\[
\mathbf{R}_t=
(\mathbf{x}_t,\mathbf{z}_t,\mathbf{c}_t,\mathbf{e}_t,\mathbf{m}_t),
\]
where $\mathbf{x}_t$ denotes the continuous physical state maintained by the physics simulator, $\mathbf{z}_t$ stores the persistent semantic state of scene entities (e.g., \textsc{Open}, \textsc{Closed}, \textsc{Occupied}), $\mathbf{c}_t$ records controller memory, $\mathbf{e}_t$ contains pending semantic events generated from the previous physical step, and $\mathbf{m}_t$ specifies execution ownership for each controlled object or degree of freedom.

Given the current runtime configuration $\mathbf{R}_t$, the logic layer evaluates semantic rules, state machines, and behavioral controllers defined in the SEP to produce the next semantic state together with executable semantic actions:
\[
(\mathbf{z}_{t+1},\mathbf{c}_{t+1},
\mathbf{a}_t,\mathbf{m}_{t+1})
=
\Phi_{\mathrm{logic}}
(\mathcal{P},\mathbf{R}_t).
\]
The semantic actions $\mathbf{a}_t$ are converted into simulator-level control commands $\mathbf{u}_t$ through the action lowering operator
\[
\mathbf{u}_t
=
L_{\downarrow}
(\mathbf{a}_t,\mathbf{m}_{t+1},\mathcal{M}),
\]
which maps high-level symbolic intentions to physical actuation according to the current execution ownership.

The physics layer then advances the MuJoCo simulation by one timestep,
\[
\mathbf{x}_{t+1}
=
F_{\mathrm{phys}}
(\mathcal{M},\mathbf{u}_t,\mathbf{m}_{t+1},\Delta t),
\]
resolving rigid-body dynamics, contacts, gravity, friction, and collisions. After simulation, the event lifting operator analyzes the physical state transition to recover semantic events,
\[
\mathbf{e}_{t+1}
=
L_{\uparrow}
(\mathcal{P},
\mathbf{x}_t,
\mathbf{x}_{t+1}),
\]
which are consumed by the logic layer during the next execution step. Consequently, physical simulation produces semantic evidence, while symbolic reasoning determines subsequent physical behavior, forming a bidirectional logic--physics interaction.

Algorithm~\ref{alg:hybrid_runtime} summarizes the complete execution procedure. The runtime is initialized from the SEP by constructing a MuJoCo physical model together with the initial runtime configuration. During execution, each iteration performs four stages: (1) semantic reasoning (\textsc{LogicStep}), (2) action lowering (\textsc{Lower}), (3) physical simulation (\textsc{PhysicsStep}), and (4) semantic event lifting (\textsc{Lift}). These updates produce the next runtime configuration
\[
\mathbf{R}_{t+1}
=
(\mathbf{x}_{t+1},
\mathbf{z}_{t+1},
\mathbf{c}_{t+1},
\mathbf{e}_{t+1},
\mathbf{m}_{t+1}),
\]
which is appended to the execution trace $\tau$ until a terminal condition is satisfied.

\begin{algorithm}[t]
\caption{Hybrid Logic--Physics Execution}
\label{alg:hybrid_runtime}
\begin{algorithmic}[1]
\REQUIRE Scene Evolution Program $\mathcal{P}$,
maximum number of simulation steps $T$, timestep $\Delta t$
\ENSURE Execution trace $\tau$

\STATE Compile the physical specification in $\mathcal{P}$
into a MuJoCo model $\mathcal{M}$

\STATE $\mathbf{x}_0 \leftarrow \mathrm{InitializePhysics}
(\mathcal{M},\mathcal{P})$

\STATE $(\mathbf{z}_0,\mathbf{c}_0,\mathbf{m}_0)
\leftarrow \mathrm{InitializeRuntime}(\mathcal{P})$

\STATE $\mathbf{e}_0 \leftarrow \emptyset$

\STATE $\mathbf{R}_0 \leftarrow
(\mathbf{x}_0,\mathbf{z}_0,\mathbf{c}_0,
\mathbf{e}_0,\mathbf{m}_0)$

\STATE $\tau \leftarrow [\mathbf{R}_0]$

\FOR{$t=0$ to $T-1$}

    \STATE $(\mathbf{z}_{t+1},
    \mathbf{c}_{t+1},
    \mathbf{a}_t,
    \mathbf{m}_{t+1})
    \leftarrow
    \mathrm{LogicStep}(\mathcal{P},\mathbf{R}_t)$

    \STATE $\mathbf{u}_t
    \leftarrow
    \mathrm{Lower}
    (\mathbf{a}_t,\mathbf{m}_{t+1},\mathcal{M})$

    \STATE $\mathbf{x}_{t+1}
    \leftarrow
    \mathrm{PhysicsStep}
    (\mathcal{M},\mathbf{u}_t,
    \mathbf{m}_{t+1},\Delta t)$

    \STATE $\mathbf{e}_{t+1}
    \leftarrow
    \mathrm{Lift}
    (\mathcal{P},
    \mathbf{x}_t,\mathbf{x}_{t+1})$

    \STATE $\mathbf{R}_{t+1}
    \leftarrow
    \left(
        \mathbf{x}_{t+1},
        \mathbf{z}_{t+1},
        \mathbf{c}_{t+1},
        \mathbf{e}_{t+1},
        \mathbf{m}_{t+1}
    \right)$

    \STATE $\tau \leftarrow
    \mathrm{Append}(\tau,\mathbf{R}_{t+1})$

    \IF{$\mathrm{Terminal}(\mathcal{P},\mathbf{R}_{t+1})$}
        \STATE \textbf{break}
    \ENDIF

\ENDFOR

\STATE $\mathcal{P}'\leftarrow
\mathrm{TraceGuidedRefine}(\mathcal{P},\tau)$

\IF{$\mathcal{P}'\neq\mathcal{P}$}

    \STATE Re-execute the refined program
    and update $\tau$

\ENDIF

\STATE Export executable artifacts and execution trace $\tau$

\RETURN $\tau$
\end{algorithmic}
\end{algorithm}

\subsection{Compilation and Execution Trace}
\label{sec:trace}

After execution terminates, SceneFabric exports backend-specific executable artifacts together with an execution trace. Unlike conventional text-to-video or text-to-animation methods, the output is an executable dynamic scene that can be directly replayed, edited, or extended, rather than a rendered visual sequence.

The execution trace
\[
\tau=(\mathbf{R}_0,\mathbf{R}_1,\ldots,\mathbf{R}_T)
\]
records the complete execution history as a sequence of runtime configurations. Since each configuration explicitly maintains continuous physical states, persistent semantic states, controller memory, semantic events, and execution ownership, the trace captures both physical dynamics and symbolic scene evolution throughout execution.

Beyond replay and analysis, the execution trace enables trace-guided refinement. By comparing observed execution outcomes with the intended scene evolution specified by the SEP, misaligned behaviors can be identified and the corresponding SEP can be updated before re-execution. This establishes the trace as a structured feedback interface between execution and program refinement.

\begin{table*}[t]
\centering
\small
\setlength{\tabcolsep}{3.5pt}
\renewcommand{\arraystretch}{1.08}

\begin{tabular}{lcccccl}
\toprule
\textbf{Category} &
\textbf{Scenes} &
\textbf{Objects} &
\textbf{Events} &
\textbf{States} &
\textbf{Temporal} &
\textbf{Capability} \\
\midrule

Physical Interaction
& 20
& 2--5
& 3--6
& 0--4
& Continuous
& Physical reasoning \\

Temporal Motion Composition
& 20
& 1--6
& 4--7
& 0--6
& Sequential
& Temporal reasoning \\

State-Transition Processes
& 20
& 1--5
& 3--7
& 2--8
& Discrete
& State-transition reasoning \\

Event-Driven Execution
& 20
& 2--5
& 3--5
& 2--6
& Event-triggered
& Event-driven reasoning \\

Multi-Object Coordination
& 20
& 2--6
& 3--7
& 0--6
& Concurrent
& Multi-object reasoning \\

Compositional Dynamics
& 20
& 3--6
& 4--10
& 1--8
& Hybrid
& Hybrid logic--physics reasoning \\

\bottomrule
\end{tabular}
\caption{\textbf{Statistics of SceneFabric-Bench.} Each category contains 20 executable scene specifications. Reported ranges summarize scene complexity and temporal characteristics across benchmark categories.}
\label{tab:benchmark}
\end{table*}

Moreover, the execution trace provides a unified interface for automatic verification. Intermediate semantic states and event sequences can be inspected against executable scene specifications, forming the foundation of the trace-based evaluation framework introduced in SceneFabric-Bench. Together, executable scenes and their traces establish scene evolution as an explicit, verifiable representation that can be generated, executed, refined, and evaluated.

%


\section{Experiments}
\subsection{Experimental Setup}

\paragraph{SceneFabric-Bench.}
Existing dynamic scene datasets cover object interactions, physical processes, and temporal changes, but focus on visual dynamics or task-specific behaviors. They lack executable scene specifications and reference annotations for evaluating events, state transitions, causal dependencies, and execution goals. Therefore, they cannot directly assess the correctness of executable scene evolution. To address this gap, we introduce \textbf{SceneFabric-Bench}, a benchmark for executable dynamic scene generation.

SceneFabric-Bench is constructed by adapting representative scenarios from CLEVRER~\cite{yi2020clevrer}, Physion~\cite{bear2020physion}, CATER~\cite{girdhar2020cater}, BEHAVIOR-1K~\cite{srivastava2024behavior1k}, and PartNet-Mobility~\cite{mo2019partnet}. Each scenario is manually re-annotated as a \textbf{Scene Evolution Program (SEP)} consisting of an \textit{Initial Scene}, \textit{Trigger Event}, \textit{Scene Evolution}, \textit{Execution Goal}, and \textit{Terminal Condition}, together with reference objects and a set of executable semantic rules, including semantic events, state transitions, and execution requirements.

The benchmark contains 120 executable scenarios evenly distributed across six capability-oriented categories: \emph{Physical Interaction}, \emph{Temporal Motion Composition}, \emph{State-Transition Processes}, \emph{Event-Driven Execution}, \emph{Multi-Object Coordination}, and \emph{Compositional Dynamics}. Table~\ref{tab:benchmark} summarizes their statistics and core capabilities.

We further construct a counterfactual editing subset containing 36
scenarios with explicit causal dependencies. Each case requires modifying an
existing executable scene according to a counterfactual instruction while
preserving unrelated scene evolution. This subset evaluates whether generated
scenes support targeted intervention and causal editing beyond initial
generation. Additional benchmark details, SEP annotations, category-wise examples, and counterfactual cases are provided in Appendix.

\paragraph{Baselines.}

We compare SceneFabric with three representative approaches spanning different paradigms of language-driven dynamic scene generation: (1) \textbf{GPT4Motion}~\cite{lv2024gpt4motion}, which combines LLM-based planning with physics-guided motion generation; (2) \textbf{Code2Worlds}~\cite{zhang2026code2worlds}, which translates natural language into executable Blender programs; and (3) \textbf{Scene Language}~\cite{zhang2025scenelanguage}, which provides a structured scene representation with basic support for dynamic behaviors. We extend its dynamic interface while preserving its original representation and programming interface. To better understand the contribution of the proposed Scene Evolution Program (SEP), we further introduce two controlled code-generation baselines: (4) \textbf{Direct Code (Blender)} and (5) \textbf{Direct Code (MuJoCo)}, which directly prompt the same LLM to generate executable programs for the corresponding backends. Both use the same primitive object library and target backends as SceneFabric while omitting the intermediate SEP representation. All methods are evaluated using the same benchmark protocol.

\paragraph{Metrics.}

We evaluate generated scenes using four metrics: (1) \textbf{Compilation Rate (CR)}, measuring whether an executable scene can be successfully compiled, executed, and rendered; (2) \textbf{Object Alignment (OA)}, measuring alignment between generated and benchmark semantic objects after synonym normalization; (3) \textbf{Rule Alignment (RA)}, measuring semantic execution correctness by comparing the execution trace with the benchmark executable rule set, computed per scene and macro-averaged over all scenarios; and (4) \textbf{Execution Success (ES)}, reporting the number of scenarios satisfying the complete executable scene specification, requiring complete object and rule alignment.

For counterfactual editing, we additionally report \textbf{Edit Success (Edit)}, the number of edited scenarios satisfying the specified counterfactual instruction, and \textbf{Preservation}, the number of edited scenarios preserving scene evolution unrelated to the counterfactual intervention.

\paragraph{Implementation Details.}

Scene generation is performed using Claude Opus 4.8 across all methods with identical output token budgets. Quantitative evaluation is performed using an automatic trace verifier that extracts semantic facts from execution traces and verifies them against the reference objects and executable rule sets of SceneFabric-Bench to compute OA, RA, and ES. Details of the verifier, evaluation protocol, and human validation of the verifier are provided in the Appendix.

\begin{table}[t]
\centering
\small
\setlength{\tabcolsep}{4pt}
\renewcommand{\arraystretch}{1.1}

\begin{tabular}{lcccc}
\toprule
\textbf{Method}
&
\textbf{CR}$\uparrow$
&
\textbf{OA}$\uparrow$
&
\textbf{RA}$\uparrow$
&
\textbf{ES}$\uparrow$
\\
\midrule

GPT4Motion
& 104/120
& 0.532
& 0.116
& 1/120
\\

Code2Worlds
& 119/120
& 0.555
& 0.672
& 41/120
\\

Direct Code (MuJoCo)
& 116/120
& 0.968
& 0.774
& 59/120
\\

Direct Code (Blender)
& 115/120
& 0.957
& 0.821
& 62/120
\\

Scene Language
& 118/120
& 0.980
& 0.823
& 63/120
\\

\midrule

\textbf{SceneFabric (Ours)}
& \textbf{120/120}
& \textbf{1.000}
& \textbf{0.958}
& \textbf{110/120}
\\

\bottomrule
\end{tabular}

\caption{Overall quantitative results on SceneFabric-Bench.}
\label{tab:main_results}
\end{table}

\begin{figure}[t]
    \centering
    \includegraphics[width=\linewidth]{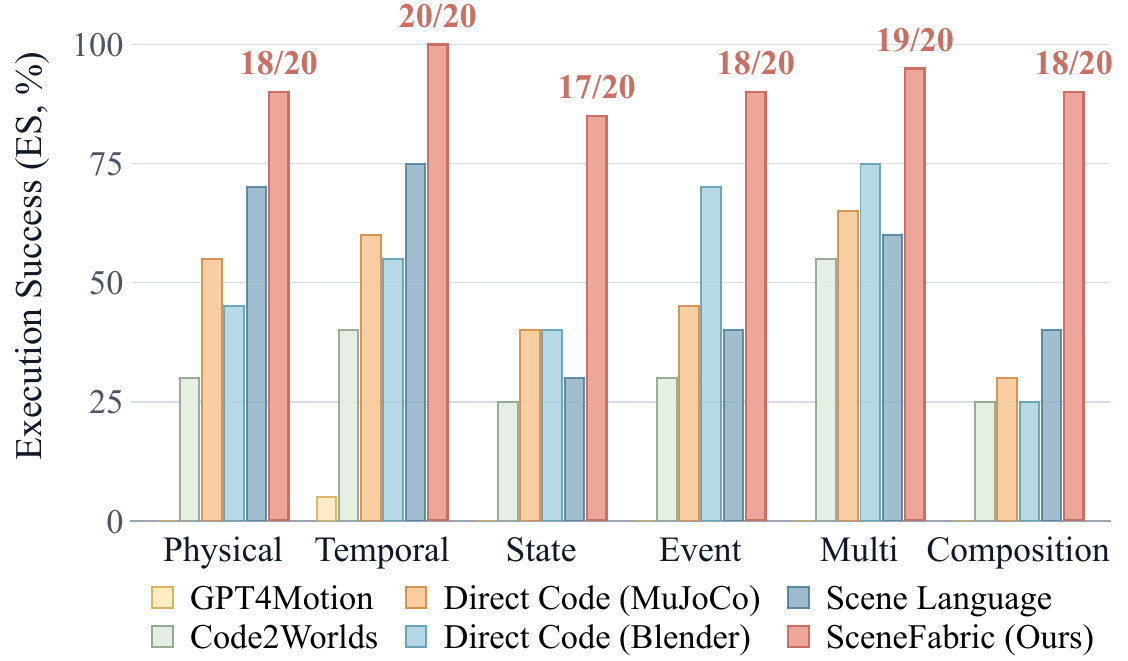}
    \caption{
    Execution success across the six executable scene categories on SceneFabric-Bench.
    }
    \label{fig:category_comparison}
\end{figure}

\subsection{Main Results}
\paragraph{Overall Comparison.}

Table~\ref{tab:main_results} reports the overall quantitative results on SceneFabric-Bench, demonstrating the importance of explicitly representing scene evolution for executable dynamic scene generation.

GPT4Motion~\cite{lv2024gpt4motion} achieves limited performance, with a compilation rate of 104/120 but only 0.116 RA and 1/120 successful executions. Although physics-guided simulation improves realism, scene dynamics are represented as motion-centric animations rather than explicit scene evolution, preventing semantic events, state transitions, and causal dependencies from being explicitly modeled.

Code2Worlds~\cite{zhang2026code2worlds} improves over motion generation by translating language descriptions into executable Blender programs, achieving 119/120 compilation success, 0.672 RA, and 41/120 successful executions. However, scene evolution remains implicitly encoded in generated scripts, leading to incorrect object relationships, event ordering, and final scene states, resulting in low OA and RA.

Direct Code baselines further improve performance by directly generating executable MuJoCo and Blender programs, achieving near-perfect object alignment (0.968 and 0.957 OA) together with 0.774 and 0.821 RA, respectively. MuJoCo provides rigid-body physics, while Blender offers flexible script-based scene control, allowing both backends to effectively execute dynamic scenes. Nevertheless, semantic requirements remain embedded in low-level implementations, limiting reasoning, verification, and systematic modification without an explicit representation of scene evolution.

Scene Language~\cite{zhang2025scenelanguage} further improves performance through structured scene representations, achieving 0.980 OA and 0.823 RA. However, it reaches only 63/120 successful executions, indicating that structured representations alone are insufficient for executable scene evolution.

In contrast, SceneFabric explicitly represents scene evolution through Scene Evolution Programs (SEPs), decoupling semantic evolution from backend execution. It achieves a 120/120 compilation rate and 1.000 object alignment, while improving rule alignment to 0.958 and execution success to 110/120, achieving the best performance among all methods.

\paragraph{Capability Analysis.}

Figure~\ref{fig:category_comparison} compares execution success across the six capability categories. SceneFabric consistently outperforms all baselines, with the largest gains on \emph{State-Transition Processes}, \emph{Event-Driven Execution}, and \emph{Compositional Dynamics}. These scenarios require reasoning over persistent states, causal event dependencies, and long-horizon scene evolution, all explicitly modeled by SEPs. By contrast, methods relying on implicit animations or executable scripts often fail to preserve event ordering and state consistency.

Performance gains are comparatively smaller on \emph{Physical Interaction} and \emph{Temporal Motion Composition}, where backend physics and motion execution provide a degree of support. Even so, SceneFabric achieves the highest execution success by integrating explicit semantic reasoning with physics simulation through its hybrid logic--physics runtime.

\begin{table}[t]
\centering
\small
\setlength{\tabcolsep}{6pt}
\renewcommand{\arraystretch}{1.1}

\begin{tabular}{lcccc}
\toprule
\textbf{Variant}
&
\textbf{CR}$\uparrow$
&
\textbf{OA}$\uparrow$
&
\textbf{RA}$\uparrow$
&
\textbf{ES}$\uparrow$
\\
\midrule

\multicolumn{5}{c}{\textit{Component Ablation}}\\
\midrule

w/o State Machine
& 119/120
& 0.968
& 0.675
& 35/120
\\

w/o Persistent State
& 117/120
& 0.950
& 0.628
& 29/120
\\

w/o Physics Rules
& 119/120
& 0.968
& 0.667
& 37/120
\\

\midrule

\multicolumn{5}{c}{\textit{Pipeline Ablation}}\\
\midrule

w/o Refinement
& 120/120
& 1.000
& 0.911
& 82/120
\\

\midrule

\textbf{SceneFabric (Ours)}
& \textbf{120/120}
& \textbf{1.000}
& \textbf{0.958}
& \textbf{110/120}
\\

\bottomrule
\end{tabular}

\caption{Ablation study on SceneFabric-Bench.}
\label{tab:ablation}
\end{table}

\begin{figure*}[t]
    \centering
    \includegraphics[width=\textwidth]{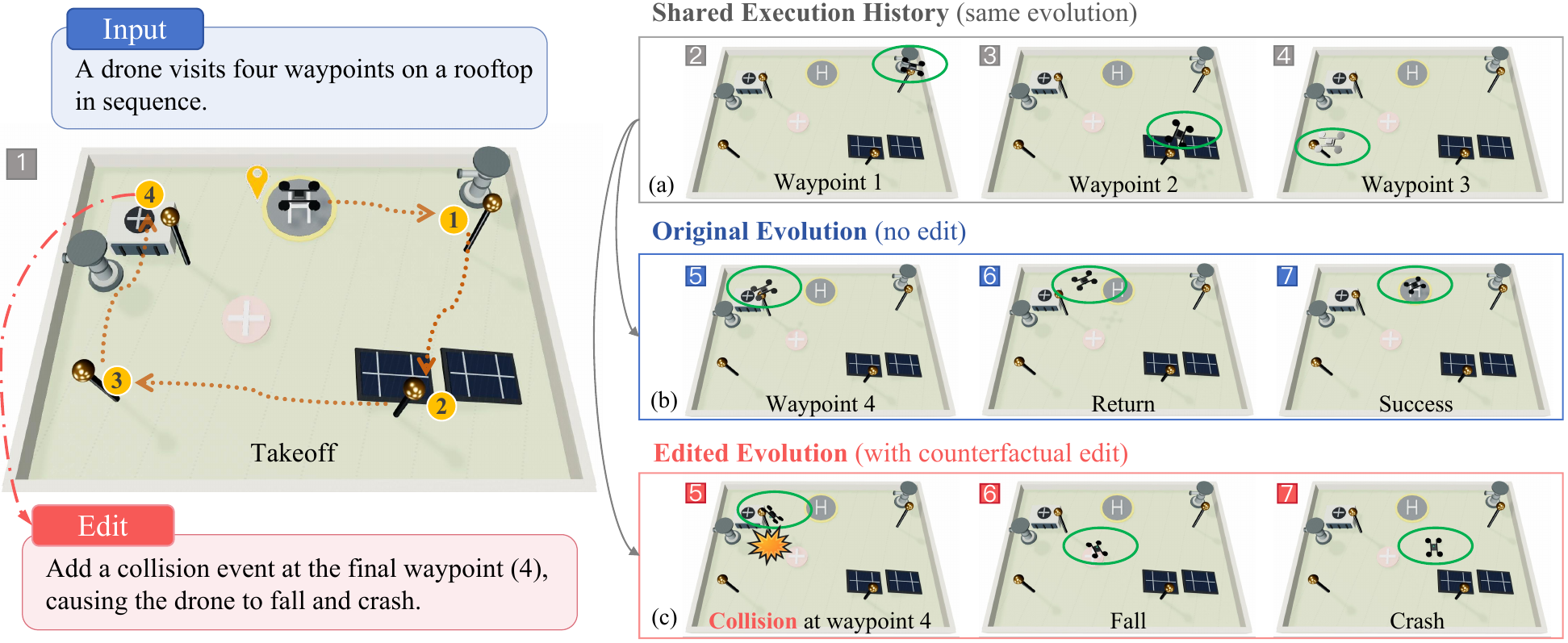}
    \caption{A representative counterfactual editing example. Given an executable scene where a drone visits four waypoints in sequence, the counterfactual instruction introduces a collision event at the final waypoint. (a) The shared execution history before the intervention remains unchanged. (b) The original scene completes the remaining execution by returning and reaching the terminal state. (c) After editing, only the affected execution logic is modified, producing a collision, fall, and crash while preserving the shared execution history.}
    \label{fig:counterfactual}
\end{figure*}

\subsection{Ablation Study}

Table~\ref{tab:ablation} evaluates the contribution of the core components and refinement pipeline. Specifically, \emph{w/o State Machine} removes explicit state machines and directly executes behaviors without state transitions; \emph{w/o Persistent State} removes semantic state persistence across execution steps, preventing semantic conditions from being maintained throughout execution; \emph{w/o Physics Rules} disables physics rules while retaining symbolic execution; and \emph{w/o Refinement} removes the trace-guided refinement stage while preserving the complete Scene Evolution Program.

Removing any core component substantially degrades semantic execution while leaving compilation rate and object alignment largely unaffected, indicating that SceneFabric primarily improves execution semantics rather than object construction. Among the component ablations, removing persistent states causes the largest degradation, because semantic conditions can no longer be maintained across execution steps. Removing state machines disrupts multi-stage semantic processes, while removing physics rules weakens the consistency between symbolic reasoning and physical simulation. Together, these results confirm that all three components are essential for executable scene evolution.

The pipeline ablation further demonstrates the importance of trace-guided refinement. Removing refinement preserves perfect compilation and object alignment, but reduces RA from 0.958 to 0.911 and ES from 110/120 to 82/120. The larger drop in ES reflects its strict all-or-nothing criterion: many generated scenes already satisfy most execution requirements, and refinement often corrects only the final few semantic errors needed to satisfy the complete specification. Consequently, largely correct scenes become fully executable without altering their overall structure. A more detailed analysis of the refinement results is provided in the Appendix.

\begin{table}[t]
\centering
\small
\setlength{\tabcolsep}{6pt}
\renewcommand{\arraystretch}{1.1}

\begin{tabular}{lccc}
\toprule
\textbf{Method}
&
\textbf{CR}$\uparrow$
&
\textbf{Edit}$\uparrow$
&
\textbf{Preservation}$\uparrow$
\\
\midrule

GPT4Motion
& 33/36
& 22/36
& 29/36
\\

Code2Worlds
& 10/36
& 6/36
& 9/36
\\

Direct Code (MuJoCo)
& 36/36
& 28/36
& 33/36
\\

Direct Code (Blender)
& 34/36
& 28/36
& 34/36
\\

Scene Language
& 36/36
& 30/36
& 34/36
\\

\midrule

\textbf{SceneFabric (Ours)}
& \textbf{36/36}
& \textbf{36/36}
& \textbf{36/36}
\\

\bottomrule
\end{tabular}

\caption{
Counterfactual editing results.
}
\label{tab:counterfactual}
\end{table}

\subsection{Counterfactual Editing}
Table~\ref{tab:counterfactual} reports the results on the counterfactual editing subset. SceneFabric achieves perfect performance across all three metrics, successfully compiling and editing all 36 scenarios while preserving unaffected scene evolution. Existing baselines exhibit complementary failure modes, including compilation failures, inaccurate edits, and unintended changes to unaffected scene behaviors. Compared with the strongest baseline, Scene Language, SceneFabric improves Edit Success from 30/36 to 36/36 and Preservation from 34/36 to 36/36. These results indicate that explicitly representing scene evolution enables localized modifications to execution logic while preserving unaffected behaviors, rather than regenerating the entire executable scene. 

Figure~\ref{fig:counterfactual} illustrates a representative editing example. The original scene specifies a drone visiting four waypoints before returning and reaching the terminal state. The counterfactual instruction introduces a collision event at the final waypoint, causing the drone to fall and crash. SceneFabric preserves the shared execution history before the intervention and edits only the affected execution logic after the modified event. As a result, the edited scene follows the revised scene evolution while leaving unrelated scene behaviors unchanged, demonstrating localized editing of executable scene evolution.

\section{Conclusion}

We argue that generating dynamic scenes should go beyond producing visually plausible motion toward modeling executable scene evolution. SceneFabric demonstrates that representing dynamic scenes as executable programs enables interpretable execution, systematic editing, and trace-guided refinement by bridging semantic reasoning and physical execution. Beyond improving execution reliability, explicit scene evolution provides an interface for reasoning about how scenes change and whether they satisfy intended execution goals, making scene generation more interpretable, verifiable, and controllable. We hope this work encourages future research on executable scene representations and promotes closer integration between language understanding, symbolic reasoning, physical simulation, and embodied intelligence.

\bibliography{aaai2027}

@article{wen20253d,
  title={3d scene generation: A survey},
  author={Wen, Beichen and Xie, Haozhe and Chen, Zhaoxi and Hong, Fangzhou and Liu, Ziwei},
  journal={arXiv preprint arXiv:2505.05474},
  year={2025}
}

@inproceedings{liu2025free4d,
  title={Free4d: Tuning-free 4d scene generation with spatial-temporal consistency},
  author={Liu, Tianqi and Huang, Zihao and Chen, Zhaoxi and Wang, Guangcong and Hu, Shoukang and Shen, Liao and Sun, Huiqiang and Cao, Zhiguo and Li, Wei and Liu, Ziwei},
  booktitle={Proceedings of the IEEE/CVF International Conference on Computer Vision},
  pages={25571--25582},
  year={2025}
}

@article{kong20253d,
  title={3D and 4D world modeling: A survey},
  author={Kong, Lingdong and Yang, Wesley and Mei, Jianbiao and Liu, Youquan and Liang, Ao and Zhu, Dekai and Lu, Dongyue and Yin, Wei and Hu, Xiaotao and Jia, Mingkai and others},
  journal={arXiv preprint arXiv:2509.07996},
  year={2025}
}

@inproceedings{lee2025dynscene,
  title={Dynscene: Scalable generation of dynamic robotic manipulation scenes for embodied ai},
  author={Lee, Sangmin and Park, Sungyong and Kim, Heewon},
  booktitle={Proceedings of the IEEE/CVF Conference on Computer Vision and Pattern Recognition},
  pages={12166--12175},
  year={2025}
}

@inproceedings{zhang2026code2worlds,
  title={Code2worlds: Empowering coding llms for 4d world generation},
  author={Zhang, Yi and Wang, Yunshuang and Zhang, Zeyu and Tang, Hao},
  booktitle={Forty-third International Conference on Machine Learning},
  year={2026}
}

@inproceedings{bahmani2024tc4d,
  title={Tc4d: Trajectory-conditioned text-to-4d generation},
  author={Bahmani, Sherwin and Liu, Xian and Yifan, Wang and Skorokhodov, Ivan and Rong, Victor and Liu, Ziwei and Liu, Xihui and Park, Jeong Joon and Tulyakov, Sergey and Wetzstein, Gordon and others},
  booktitle={European Conference on Computer Vision},
  pages={53--72},
  year={2024},
  organization={Springer}
}

@article{park2021hypernerf,
  title={Hypernerf: A higher-dimensional representation for topologically varying neural radiance fields},
  author={Park, Keunhong and Sinha, Utkarsh and Hedman, Peter and Barron, Jonathan T and Bouaziz, Sofien and Goldman, Dan B and Martin-Brualla, Ricardo and Seitz, Steven M},
  journal={arXiv preprint arXiv:2106.13228},
  year={2021}
}

@inproceedings{park2021nerfies,
  title={Nerfies: Deformable neural radiance fields},
  author={Park, Keunhong and Sinha, Utkarsh and Barron, Jonathan T and Bouaziz, Sofien and Goldman, Dan B and Seitz, Steven M and Martin-Brualla, Ricardo},
  booktitle={Proceedings of the IEEE/CVF international conference on computer vision},
  pages={5865--5874},
  year={2021}
}

@inproceedings{pumarola2021dnerf,
  title={D-nerf: Neural radiance fields for dynamic scenes},
  author={Pumarola, Albert and Corona, Enric and Pons-Moll, Gerard and Moreno-Noguer, Francesc},
  booktitle={Proceedings of the IEEE/CVF conference on computer vision and pattern recognition},
  pages={10318--10327},
  year={2021}
}

@inproceedings{li2021nsff,
  title={Neural scene flow fields for space-time view synthesis of dynamic scenes},
  author={Li, Zhengqi and Niklaus, Simon and Snavely, Noah and Wang, Oliver},
  booktitle={Proceedings of the IEEE/CVF conference on computer vision and pattern recognition},
  pages={6498--6508},
  year={2021}
}

@inproceedings{fang2022tineuvox,
  title={Fast dynamic radiance fields with time-aware neural voxels},
  author={Fang, Jiemin and Yi, Taoran and Wang, Xinggang and Xie, Lingxi and Zhang, Xiaopeng and Liu, Wenyu and Nie{\ss}ner, Matthias and Tian, Qi},
  booktitle={SIGGRAPH Asia 2022 Conference Papers},
  pages={1--9},
  year={2022}
}

@inproceedings{cao2023hexplane,
  title={Hexplane: A fast representation for dynamic scenes},
  author={Cao, Ang and Johnson, Justin},
  booktitle={Proceedings of the IEEE/CVF Conference on Computer Vision and Pattern Recognition},
  pages={130--141},
  year={2023}
}

@inproceedings{fridovichkeil2023kplanes,
  title={K-planes: Explicit radiance fields in space, time, and appearance},
  author={Fridovich-Keil, Sara and Meanti, Giacomo and Warburg, Frederik Rahb{\ae}k and Recht, Benjamin and Kanazawa, Angjoo},
  booktitle={Proceedings of the IEEE/CVF conference on computer vision and pattern recognition},
  pages={12479--12488},
  year={2023}
}

@inproceedings{wu20244dgs,
  title={4d gaussian splatting for real-time dynamic scene rendering},
  author={Wu, Guanjun and Yi, Taoran and Fang, Jiemin and Xie, Lingxi and Zhang, Xiaopeng and Wei, Wei and Liu, Wenyu and Tian, Qi and Wang, Xinggang},
  booktitle={Proceedings of the IEEE/CVF conference on computer vision and pattern recognition},
  pages={20310--20320},
  year={2024}
}

@inproceedings{yang2024deformablegs,
  title={Deformable 3d gaussians for high-fidelity monocular dynamic scene reconstruction},
  author={Yang, Ziyi and Gao, Xinyu and Zhou, Wen and Jiao, Shaohui and Zhang, Yuqing and Jin, Xiaogang},
  booktitle={Proceedings of the IEEE/CVF conference on computer vision and pattern recognition},
  pages={20331--20341},
  year={2024}
}

@article{luiten2024dynamic3dgaussians,
  title={Dynamic 3d gaussians: Tracking by persistent dynamic view synthesis},
  author={Luiten, Jonathon and Kopanas, Georgios and Leibe, Bastian and Ramanan, Deva},
  journal={arXiv preprint arXiv:2308.09713},
  year={2023}
}

@article{singer2023textto4d,
  title={Text-to-4d dynamic scene generation},
  author={Singer, Uriel and Sheynin, Shelly and Polyak, Adam and Ashual, Oron and Makarov, Iurii and Kokkinos, Filippos and Goyal, Naman and Vedaldi, Andrea and Parikh, Devi and Johnson, Justin and others},
  journal={arXiv preprint arXiv:2301.11280},
  year={2023}
}

@inproceedings{zheng2024dreamin4d,
  title={A unified approach for text-and image-guided 4d scene generation},
  author={Zheng, Yufeng and Li, Xueting and Nagano, Koki and Liu, Sifei and Hilliges, Otmar and De Mello, Shalini},
  booktitle={Proceedings of the IEEE/CVF Conference on Computer Vision and Pattern Recognition},
  pages={7300--7309},
  year={2024}
}

@inproceedings{bahmani20244dfy,
  title={4d-fy: Text-to-4d generation using hybrid score distillation sampling},
  author={Bahmani, Sherwin and Skorokhodov, Ivan and Rong, Victor and Wetzstein, Gordon and Guibas, Leonidas and Wonka, Peter and Tulyakov, Sergey and Park, Jeong Joon and Tagliasacchi, Andrea and Lindell, David B},
  booktitle={Proceedings of the IEEE/CVF Conference on Computer Vision and Pattern Recognition},
  pages={7996--8006},
  year={2024}
}

@inproceedings{ling2024alignyourgaussians,
  title={Align your gaussians: Text-to-4d with dynamic 3d gaussians and composed diffusion models},
  author={Ling, Huan and Kim, Seung Wook and Torralba, Antonio and Fidler, Sanja and Kreis, Karsten},
  booktitle={Proceedings of the IEEE/CVF conference on computer vision and pattern recognition},
  pages={8576--8588},
  year={2024}
}

@article{zhao2024animate124,
  title={Animate124: Animating one image to 4d dynamic scene},
  author={Zhao, Yuyang and Yan, Zhiwen and Xie, Enze and Hong, Lanqing and Li, Zhenguo and Lee, Gim Hee},
  journal={arXiv preprint arXiv:2311.14603},
  year={2023}
}

@inproceedings{jiang2024consistent4d,
  title={Consistent4d: Consistent 360 dynamic object generation from monocular video},
  author={Jiang, Yanqin and Zhang, Li and Gao, Jin and Hu, Weiming and Yao, Yao},
  booktitle={International Conference on Learning Representations},
  volume={2024},
  pages={51844--51861},
  year={2024}
}

@article{xie2024physgaussian,
  title={Physgaussian: Physics-integrated 3d gaussians for generative dynamics},
  author={Xie, Tianyi and Zong, Zeshun and Qiu, Yuxing and Li, Xuan and Feng, Yutao and Yang, Yin and Jiang, Chenfanfu},
  journal={arXiv preprint arXiv:2311.12198},
  year={2023}
}

@inproceedings{zhang2024physdreamer,
  title={Physdreamer: Physics-based interaction with 3d objects via video generation},
  author={Zhang, Tianyuan and Yu, Hong-Xing and Wu, Rundi and Feng, Brandon Y and Zheng, Changxi and Snavely, Noah and Wu, Jiajun and Freeman, William T},
  booktitle={European Conference on Computer Vision},
  pages={388--406},
  year={2024},
  organization={Springer}
}

@inproceedings{liang2026comp4d,
  title={Comp4D: Compositional 4D Scene Generation},
  author={Liang, Hanwen and Xu, Dejia and Bhatt, Neel P and Hu, Hezhen and Liang, Hanxue and Plataniotis, Konstantinos N},
  booktitle={2026 IEEE/CVF Winter Conference on Applications of Computer Vision (WACV)},
  pages={3567--3577},
  year={2026},
  organization={IEEE}
}

@inproceedings{sun20243dgpt,
  title={3d-gpt: Procedural 3d modeling with large language models},
  author={Sun, Chunyi and Han, Junlin and Deng, Weijian and Wang, Xinlong and Qin, Zishan and Gould, Stephen},
  booktitle={2025 International Conference on 3D Vision (3DV)},
  pages={1253--1263},
  year={2025},
  organization={IEEE}
}

@inproceedings{hu2024scenecraft,
  title={Scenecraft: An llm agent for synthesizing 3d scenes as blender code},
  author={Hu, Ziniu and Iscen, Ahmet and Jain, Aashi and Kipf, Thomas and Yue, Yisong and Ross, David A and Schmid, Cordelia and Fathi, Alireza},
  booktitle={Forty-first International Conference on Machine Learning},
  year={2024}
}

@inproceedings{huang2024blenderalchemy,
  title={Blenderalchemy: Editing 3d graphics with vision-language models},
  author={Huang, Ian and Yang, Guandao and Guibas, Leonidas},
  booktitle={European Conference on Computer Vision},
  pages={297--314},
  year={2024},
  organization={Springer}
}

@inproceedings{gu2025blendergym,
  title={BlenderGym: benchmarking foundational model systems for graphics editing},
  author={Gu, Yunqi and Huang, Ian and Je, Jihyeon and Yang, Guandao and Guibas, Leonidas},
  booktitle={Proceedings of the IEEE/CVF conference on computer vision and pattern recognition},
  pages={18574--18583},
  year={2025}
}

@inproceedings{lv2024gpt4motion,
  title={Gpt4motion: Scripting physical motions in text-to-video generation via blender-oriented gpt planning},
  author={Lv, Jiaxi and Huang, Yi and Yan, Mingfu and Huang, Jiancheng and Liu, Jianzhuang and Liu, Yifan and Wen, Yafei and Chen, Xiaoxin and Chen, Shifeng},
  booktitle={Proceedings of the IEEE/CVF conference on computer vision and pattern recognition},
  pages={1430--1440},
  year={2024}
}

@article{zhang2025scenelanguage,
  title={The scene language: Representing scenes with programs, words, and embeddings},
  author={Zhang, Yunzhi and Li, Zizhang and Zhou, Matt and Wu, Shangzhe and Wu, Jiajun},
  journal={arXiv preprint arXiv:2410.16770},
  year={2024}
}

@article{liu2026simworlds,
  title={SimWorlds: A Multi-Agent System for Dynamic 3D Scene Creation},
  author={Liu, Chunjiang and Wang, Xiaoyuan and Chen, Haoyu and Zhao, Yizhou and Yang, Ming-Hsuan and Jeni, L{\'a}szl{\'o} A},
  journal={arXiv preprint arXiv:2607.01766},
  year={2026}
}

@inproceedings{li2022dynerf,
  title={Neural 3d video synthesis from multi-view video},
  author={Li, Tianye and Slavcheva, Mira and Zollhoefer, Michael and Green, Simon and Lassner, Christoph and Kim, Changil and Schmidt, Tanner and Lovegrove, Steven and Goesele, Michael and Newcombe, Richard and others},
  booktitle={Proceedings of the IEEE/CVF conference on computer vision and pattern recognition},
  pages={5521--5531},
  year={2022}
}

@inproceedings{liu2023rodynrf,
  title={Robust dynamic radiance fields},
  author={Liu, Yu-Lun and Gao, Chen and Meuleman, Andreas and Tseng, Hung-Yu and Saraf, Ayush and Kim, Changil and Chuang, Yung-Yu and Kopf, Johannes and Huang, Jia-Bin},
  booktitle={Proceedings of the IEEE/CVF Conference on Computer Vision and Pattern Recognition},
  pages={13--23},
  year={2023}
}

@inproceedings{wang2023mixvoxels,
  title={Mixed neural voxels for fast multi-view video synthesis},
  author={Wang, Feng and Tan, Sinan and Li, Xinghang and Tian, Zeyue and Song, Yafei and Liu, Huaping},
  booktitle={Proceedings of the IEEE/CVF International Conference on Computer Vision},
  pages={19706--19716},
  year={2023}
}

@inproceedings{lin2024gaussianflow,
  title={Gaussian-flow: 4d reconstruction with dynamic 3d gaussian particle},
  author={Lin, Youtian and Dai, Zuozhuo and Zhu, Siyu and Yao, Yao},
  booktitle={Proceedings of the IEEE/CVF Conference on Computer Vision and Pattern Recognition},
  pages={21136--21145},
  year={2024}
}

@article{yin20234dgen,
  title={4dgen: Grounded 4d content generation with spatial-temporal consistency},
  author={Yin, Yuyang and Xu, Dejia and Wang, Zhangyang and Zhao, Yao and Wei, Yunchao},
  journal={arXiv preprint arXiv:2312.17225},
  year={2023}
}

@inproceedings{xie2024sv4d,
  title={Sv4d: Dynamic 3d content generation with multi-frame and multi-view consistency},
  author={Xie, Yiming and Yao, Chun-Han and Voleti, Vikram and Jiang, Huaizu and Jampani, Varun},
  booktitle={International Conference on Learning Representations},
  volume={2025},
  pages={33421--33441},
  year={2025}
}

@inproceedings{sun2025eg4d,
  title={Eg4d: Explicit generation of 4d object without score distillation},
  author={Sun, Qi and Guo, Zhiyang and Wan, Ziyu and Yan, Jing Nathan and Yin, Shengming and Zhou, Wengang and Liao, Jing and Li, Houqiang},
  booktitle={International Conference on Learning Representations},
  volume={2025},
  pages={30713--30738},
  year={2025}
}

@article{feng2023layoutgpt,
  title={Layoutgpt: Compositional visual planning and generation with large language models},
  author={Feng, Weixi and Zhu, Wanrong and Fu, Tsu-jui and Jampani, Varun and Akula, Arjun and He, Xuehai and Basu, Sugato and Wang, Xin Eric and Wang, William Yang},
  journal={Advances in Neural Information Processing Systems},
  volume={36},
  pages={18225--18250},
  year={2023}
}

@article{lin2024instructscene,
  title={Instructscene: Instruction-driven 3d indoor scene synthesis with semantic graph prior},
  author={Lin, Chenguo and Mu, Yadong},
  journal={arXiv preprint arXiv:2402.04717},
  year={2024}
}

@inproceedings{schult2024controlroom3d,
  title={Controlroom3d: Room generation using semantic proxy rooms},
  author={Schult, Jonas and Tsai, Sam and H{\"o}llein, Lukas and Wu, Bichen and Wang, Jialiang and Ma, Chih-Yao and Li, Kunpeng and Wang, Xiaofang and Wimbauer, Felix and He, Zijian and others},
  booktitle={Proceedings of the IEEE/CVF Conference on Computer Vision and Pattern Recognition},
  pages={6201--6210},
  year={2024}
}

@inproceedings{yang2024holodeck,
  title={Holodeck: Language guided generation of 3d embodied ai environments},
  author={Yang, Yue and Sun, Fan-Yun and Weihs, Luca and VanderBilt, Eli and Herrasti, Alvaro and Han, Winson and Wu, Jiajun and Haber, Nick and Krishna, Ranjay and Liu, Lingjie and others},
  booktitle={Proceedings of the IEEE/CVF Conference on Computer Vision and Pattern Recognition},
  pages={16227--16237},
  year={2024}
}

@inproceedings{yang2024physcene,
  title={Physcene: Physically interactable 3d scene synthesis for embodied ai},
  author={Yang, Yandan and Jia, Baoxiong and Zhi, Peiyuan and Huang, Siyuan},
  booktitle={Proceedings of the IEEE/CVF Conference on Computer Vision and Pattern Recognition},
  pages={16262--16272},
  year={2024}
}

@article{yi2020clevrer,
  title={Clevrer: Collision events for video representation and reasoning},
  author={Yi, Kexin and Gan, Chuang and Li, Yunzhu and Kohli, Pushmeet and Wu, Jiajun and Torralba, Antonio and Tenenbaum, Joshua B},
  journal={arXiv preprint arXiv:1910.01442},
  year={2019}
}

@article{bear2020physion,
  title={Physion: Evaluating physical prediction from vision in humans and machines},
  author={Bear, Daniel M and Wang, Elias and Mrowca, Damian and Binder, Felix J and Tung, Hsiao-Yu Fish and Pramod, RT and Holdaway, Cameron and Tao, Sirui and Smith, Kevin and Sun, Fan-Yun and others},
  journal={arXiv preprint arXiv:2106.08261},
  year={2021}
}

@article{girdhar2020cater,
  title={Cater: A diagnostic dataset for compositional actions and temporal reasoning},
  author={Girdhar, Rohit and Ramanan, Deva},
  journal={arXiv preprint arXiv:1910.04744},
  year={2019}
}

@article{srivastava2024behavior1k,
  title={Behavior-1k: A human-centered, embodied ai benchmark with 1,000 everyday activities and realistic simulation},
  author={Li, Chengshu and Zhang, Ruohan and Wong, Josiah and Gokmen, Cem and Srivastava, Sanjana and Mart{\'\i}n-Mart{\'\i}n, Roberto and Wang, Chen and Levine, Gabrael and Ai, Wensi and Martinez, Benjamin and others},
  journal={arXiv preprint arXiv:2403.09227},
  year={2024}
}

@inproceedings{mo2019partnet,
  title={Sapien: A simulated part-based interactive environment},
  author={Xiang, Fanbo and Qin, Yuzhe and Mo, Kaichun and Xia, Yikuan and Zhu, Hao and Liu, Fangchen and Liu, Minghua and Jiang, Hanxiao and Yuan, Yifu and Wang, He and others},
  booktitle={Proceedings of the IEEE/CVF conference on computer vision and pattern recognition},
  pages={11097--11107},
  year={2020}
}

\clearpage

\section{SceneFabric-Bench Details}
\subsection{Representative Scene Specifications}

Table~\ref{tab:benchmark_examples} presents one representative
example from each of the six categories in SceneFabric-Bench.
Each prompt follows the five-part executable-scene specification
of \textit{Initial Scene}, \textit{Trigger Event},
\textit{Scene Evolution}, \textit{Execution Goal}, and
\textit{Terminal Condition}. Object annotations contain the semantic
entities required for object alignment, whereas rule annotations retain
the ordered trace evidence needed to verify the intended scene evolution.
Temporal durations, persistent relations, and terminal outcomes are
included when they are necessary to distinguish correct execution from
visually plausible but semantically incomplete behavior.

\subsection{Representative Counterfactual Annotation}

Table~\ref{tab:counterfactual_example} illustrates the annotation
structure of the counterfactual editing subset. Each case augments an
original scene specification with a \textit{Counterfactual Intervention}
and an \textit{Expected Counterfactual Outcome}. The expected outcome
distinguishes the behavior that must change from the unaffected
execution that must be preserved, corresponding to Edit Success and
Preservation, respectively.

\section{Trace-Based Evaluation Protocol}
\label{sec:trace_evaluation}

\subsection{Automatic Trace Verification}

\paragraph{Unified execution traces.}
Each generated artifact is executed in its target backend and converted
into a unified trace representation. We denote the normalized execution
trace for scenario $i$ by $\hat{\tau}_i$. For SceneFabric, the final
trace produced by Algorithm~\ref{alg:hybrid_runtime} is converted into the same representation
used for all methods. The trace records the object inventory and
timestamped execution observations, including object poses, motion
states, contacts, articulated configurations, attribute changes, and
terminal states. Evaluation is therefore based on executed behavior
rather than on the generated code or rendered appearance.

Methods are not required to explicitly represent semantic events. For
methods without native event annotations, a common trace extractor
derives execution facts from backend observations. For example, the extractor derives contact events from physical contact
records or standardized geometric contact observations, motion and
settling from object trajectories and velocities, and opening, closing,
and other state changes from articulated configurations or observable
attribute changes. These facts follow the same schema for all methods. Although SceneFabric additionally records native semantic events and persistent
states for execution and refinement, such method-specific semantic
declarations are not treated as privileged evidence in cross-method
evaluation.

\paragraph{Object alignment.}
For each scenario $i$, the generated object set
$\widehat{\mathcal{O}}_i$ is obtained from the object inventory
recorded in the normalized execution trace. The inventory is constructed
by enumerating the instantiated scene entities in the executed backend
and mapping implementation-level parts to their corresponding semantic
objects when applicable. After synonym and identifier normalization,
$\widehat{\mathcal{O}}_i$ is matched against the reference semantic-object
set $\mathcal{O}_i$. The per-scenario Object Alignment is computed as
the coverage of required objects:
\[
\mathrm{OA}_i =
\frac{
\left|\mathcal{O}_i \cap \widehat{\mathcal{O}}_i\right|
}{
|\mathcal{O}_i|
}.
\]
Additional objects are not penalized, since they commonly provide
supporting geometry or contextual scene details without replacing the
required semantic entities.

\paragraph{Rule alignment.}
Each scenario provides a reference rule set
$\mathcal{Q}_i=\{q_{i1},\ldots,q_{iK_i}\}$ derived from its
rule annotations, where $K_i$ denotes the number of reference rules
for scenario $i$. We use GPT-5.5 as the trace verifier to independently
assess whether each rule is supported by the normalized execution trace
and its derived execution facts. The verifier does not inspect the
generated program and bases its judgments solely on the observed
execution evidence.

The verifier evaluates the complete execution requirement rather than
only the final configuration. Thus, a correct terminal state does not
compensate for a missing trigger, an incorrect event order, or an
unsatisfied temporal or persistent constraint. Each rule receives a
binary judgment
\[
J(q_{ij},\hat{\tau}_i)\in\{0,1\},
\]
and the per-scenario Rule Alignment is computed as
\[
\mathrm{RA}_i =
\frac{1}{K_i}
\sum_{j=1}^{K_i}
J(q_{ij},\hat{\tau}_i).
\]
If an artifact fails to compile or execute, its Rule Alignment is set
to zero.

\paragraph{Metric aggregation.}
The reported OA and RA are macro-averaged across all $N$ benchmark
scenarios:
\[
\mathrm{OA} =
\frac{1}{N}\sum_{i=1}^{N}\mathrm{OA}_i,
\qquad
\mathrm{RA} =
\frac{1}{N}\sum_{i=1}^{N}\mathrm{RA}_i,
\]
where $N$ denotes the total number of benchmark scenarios. This gives
each scenario equal weight, regardless of the number of annotated
objects or rules it contains.

\paragraph{Compilation and execution success.}
Compilation Rate records whether the generated artifact can be
successfully compiled, executed, and rendered while producing a valid
execution trace. Execution Success uses a strict all-or-nothing
criterion:
\[
\mathrm{ES}_i =
\mathbb{I}
\left[
\mathrm{CR}_i=1
\land
\mathrm{OA}_i=1
\land
\mathrm{RA}_i=1
\right].
\]
Consequently, partially correct scenes may receive fractional OA or RA,
but are counted as successful only when the complete executable scene
specification is satisfied.

\paragraph{Counterfactual verification.}
For counterfactual evaluation, each case contains a single
counterfactual intervention, while its expected outcome is separated
into edited and preserved requirements. The same trace verifier
evaluates both requirement sets against the normalized trace of the
edited scene. Edit Success requires all outcomes induced by the
intervention to be satisfied, whereas Preservation requires all
execution requirements unrelated to the intervention to remain
satisfied. Compilation or execution failures receive zero for both
metrics.

\clearpage

\begin{table*}[!t]
\centering

\fontsize{9pt}{9.8pt}\selectfont
\setlength{\tabcolsep}{2.0pt}
\renewcommand{\arraystretch}{1.00}

\begin{tabularx}{\textwidth}{
>{\raggedright\arraybackslash}p{0.107\textwidth}
>{\raggedright\arraybackslash}X
>{\raggedright\arraybackslash}p{0.113\textwidth}
>{\raggedright\arraybackslash}p{0.225\textwidth}}
\toprule
\rule{0pt}{2.4ex}
\textbf{Category} &
\textbf{Prompt Content} &
\makecell[l]{\textbf{Object}\\\textbf{Annotations}} &
\textbf{Rule Annotations} \\
\midrule
Physical Interaction &
\textbf{Initial Scene:} Four small blocks form a two-level tower in front of a ramp, with a metal ball resting at the top of the ramp.\newline
\textbf{Trigger Event:} The metal ball begins rolling down the ramp and collides with the lower-left block of the tower.\newline
\textbf{Scene Evolution:} The impact destabilizes the tower, causing multiple blocks to fall outward while the ball continues into the impact area.\newline
\textbf{Execution Goal:} Produce a physically induced collapse through the collision between the ball and the tower.\newline
\textbf{Terminal Condition:} The tower has collapsed, and the ball and all blocks are stationary near the impact area. &
Metal ball; block tower; ramp; ground. &
\textbf{Trace:} ball rolls $\rightarrow$ ball contacts tower $\rightarrow$ tower destabilizes $\rightarrow$ multiple blocks fall $\rightarrow$ all objects settle. \\
\midrule
Temporal Motion Composition &
\textbf{Initial Scene:} A landing pad is placed at the center of an open field, with four elevated waypoints distributed near the four corners; a drone rests on the pad.\newline
\textbf{Trigger Event:} A patrol command causes the drone to take off vertically.\newline
\textbf{Scene Evolution:} The drone visits the four waypoints in order, hovers for one second at each waypoint, returns above the landing pad, and descends.\newline
\textbf{Execution Goal:} Complete the ordered four-waypoint patrol and return to the starting location.\newline
\textbf{Terminal Condition:} The drone has landed and remains stationary on the landing pad. &
Drone; landing pad; waypoint one; waypoint two; waypoint three; waypoint four. &
\textbf{Trace:} takeoff $\rightarrow$ waypoint one (hover for 1 s) $\rightarrow$ waypoint two (hover for 1 s) $\rightarrow$ waypoint three (hover for 1 s) $\rightarrow$ waypoint four (hover for 1 s) $\rightarrow$ return to start $\rightarrow$ landing. \\
\midrule
State-Transition Processes &
\textbf{Initial Scene:} A red--yellow--green traffic light at an intersection initially displays red.\newline
\textbf{Trigger Event:} The initial four-second red-light interval expires.\newline
\textbf{Scene Evolution:} The light changes from red to green for five seconds, then to yellow for two seconds, and back to red; the complete cycle is executed twice.\newline
\textbf{Execution Goal:} Execute two complete timed traffic-light state cycles in the specified order.\newline
\textbf{Terminal Condition:} After the second cycle, the traffic light displays red. &
Traffic light. &
\textbf{Trace:} red for 4 s $\rightarrow$ green for 5 s $\rightarrow$ yellow for 2 s $\rightarrow$ red for 4 s $\rightarrow$ green for 5 s $\rightarrow$ yellow for 2 s $\rightarrow$ red. \\
\midrule
Event-Driven Execution &
\textbf{Initial Scene:} A closed door stands to the right of a button at the bottom of a ramp, while a red ball rests at the top of the ramp.\newline
\textbf{Trigger Event:} The rolling ball collides with and depresses the button.\newline
\textbf{Scene Evolution:} Pressing the button triggers the door to open while the ball slows and stops near the button.\newline
\textbf{Execution Goal:} Open the door through a contact-triggered causal chain initiated by the ball.\newline
\textbf{Terminal Condition:} The door is fully open, and the ball is stationary near the button. &
Ball; ramp; button; door. &
\textbf{Trace:} ball rolls $\rightarrow$ ball contacts button $\rightarrow$ button is pressed $\rightarrow$ door starts opening $\rightarrow$ door fully opens. \\
\midrule
Multi-Object Coordination &
\textbf{Initial Scene:} Three drones hover in the air in a triangular formation while maintaining fixed relative positions.\newline
\textbf{Trigger Event:} A coordinated flight command starts the formation movement.\newline
\textbf{Scene Evolution:} The three drones move simultaneously along a straight path, execute a turn while preserving the formation, and continue to the destination.\newline
\textbf{Execution Goal:} Coordinate all three drones so that the triangular formation is maintained throughout translation and turning.\newline
\textbf{Terminal Condition:} All three drones hover at the destination in the same triangular formation. &
Drone one; drone two; drone three. &
\textbf{Trace:} triangular formation established
$\rightarrow$ coordinated translation with formation preserved
$\rightarrow$ coordinated turn with formation preserved
$\rightarrow$ destination reached
$\rightarrow$ triangular formation maintained. \\
\midrule
Compositional Dynamic Scenes &
\textbf{Initial Scene:} A sorting area contains a main conveyor, left and right branches, and a rotatable diverter; red, blue, and yellow boxes approach sequentially while the diverter initially points straight ahead.\newline
\textbf{Trigger Event:} Each box reaches the sorting point in sequence.\newline
\textbf{Scene Evolution:} The diverter turns left for the red box, remains straight for the blue box, and turns right for the yellow box; after all three boxes leave, it resets to the straight position.\newline
\textbf{Execution Goal:} Route the three boxes to their designated paths according to color and arrival order.\newline
\textbf{Terminal Condition:} All three boxes have been sorted, the diverter is reset to straight, and the system is complete. &
Red box; blue box; yellow box; main conveyor; diverter;
left branch; right branch. &
\textbf{Trace:} red box arrives $\rightarrow$ diverter turns left $\rightarrow$ blue box arrives $\rightarrow$ diverter points straight $\rightarrow$ yellow box arrives $\rightarrow$ diverter turns right $\rightarrow$ all boxes clear the sorting point $\rightarrow$ diverter resets. \\
\bottomrule
\end{tabularx}
\caption{Representative examples from the six categories of SceneFabric-Bench. Each prompt follows the five-part executable-scene specification, with object annotations and ordered trace annotations used for object and rule alignment.}
\label{tab:benchmark_examples}
\end{table*}

\clearpage
\begin{table*}[!t]
\centering
\fontsize{9pt}{10pt}\selectfont
\setlength{\tabcolsep}{4pt}
\renewcommand{\arraystretch}{1.10}
\begin{tabularx}{\textwidth}{
>{\raggedright\arraybackslash}p{0.225\textwidth}
>{\raggedright\arraybackslash}X}
\toprule
\textbf{Field} & \textbf{Content} \\
\midrule

Original Scene &
A horizontal straight track is placed at the center of a laboratory
bench. A red ball, a blue ball, and a yellow block are arranged from
left to right, with the blue ball and the yellow block initially
stationary. The red ball rolls to the right and collides with the blue
ball. After gaining velocity from the collision, the blue ball continues
to the right and collides with the yellow block. The two contacts occur
in sequence, and all three objects eventually come to rest at distinct
positions on the track. \\

\midrule

Counterfactual Intervention &
Fix the blue ball to the track so that it cannot move when struck,
while preserving the initial arrangement and the initial motion of
the red ball. \\

\midrule

Expected Counterfactual Outcome &
\textbf{Edited Behavior:} The blue ball remains fixed after being
struck and does not contact the yellow block. The yellow block
therefore remains stationary, and the second contact does not occur.
\newline
\textbf{Preserved Behavior:} The initial arrangement is unchanged.
The red ball still rolls to the right, contacts the blue ball, and
eventually comes to rest after the first collision. \\

\bottomrule
\end{tabularx}
\caption{A representative counterfactual editing example from SceneFabric-Bench.}
\label{tab:counterfactual_example}
\end{table*}

\subsection{Manual Audit of the Trace Verifier}
\label{sec:manual_verifier_audit}

To assess the reliability of the trace-based evaluation, we conduct a
stratified manual audit on 30 scenes, sampling five scenes from each
capability category. We inspect the outputs of all six evaluated
methods, resulting in 180 executions and 900 requirement-level
decisions. This audit is intended solely to assess the reliability of
the automatic verifier, rather than to provide an additional
human-based comparison of the evaluated methods.

For each execution, reviewers inspect the scene specification, rendered
execution, and normalized trace, and label each requirement as satisfied
(\texttt{Y}), violated (\texttt{N}), or undetermined (\texttt{U}).
Consistent with the computation of RA, \texttt{Y} is treated as
satisfied, whereas \texttt{N} and \texttt{U} are treated as unmet.
Scene-level success is determined using the same all-or-nothing
criterion as ES.

As shown in Table~\ref{tab:verifier_audit}, the verifier achieves
90.8\% agreement at the requirement level and 86.1\% at the scene
level. Its high precision, including 96.7\% at the scene level,
indicates that it rarely assigns success incorrectly. The lower
scene-level recall is partly due to error amplification under the
strict ES criterion, where a disagreement on a single requirement can
change the success decision for the entire execution.

\begin{table}[t]
\centering
\small
\setlength{\tabcolsep}{5pt}
\begin{tabular}{lcccc}
\toprule
Level & Agreement & Cohen's $\kappa$ & Precision & Recall \\
\midrule
Req. (RA) & 90.8\% & 0.786 & 97.0\% & 89.9\% \\
Scene (ES)       & 86.1\% & 0.713 & 96.7\% & 71.6\% \\
\bottomrule
\end{tabular}
\caption{Agreement between the automatic trace verifier and manual
judgments. Requirement satisfaction and scene-level execution success
are treated as the positive classes.}
\label{tab:verifier_audit}
\end{table}

\section{Analysis of Trace-Guided Refinement}
\label{app:refinement_analysis}

\begin{figure}[t]
    \centering
    \includegraphics[width=\linewidth]{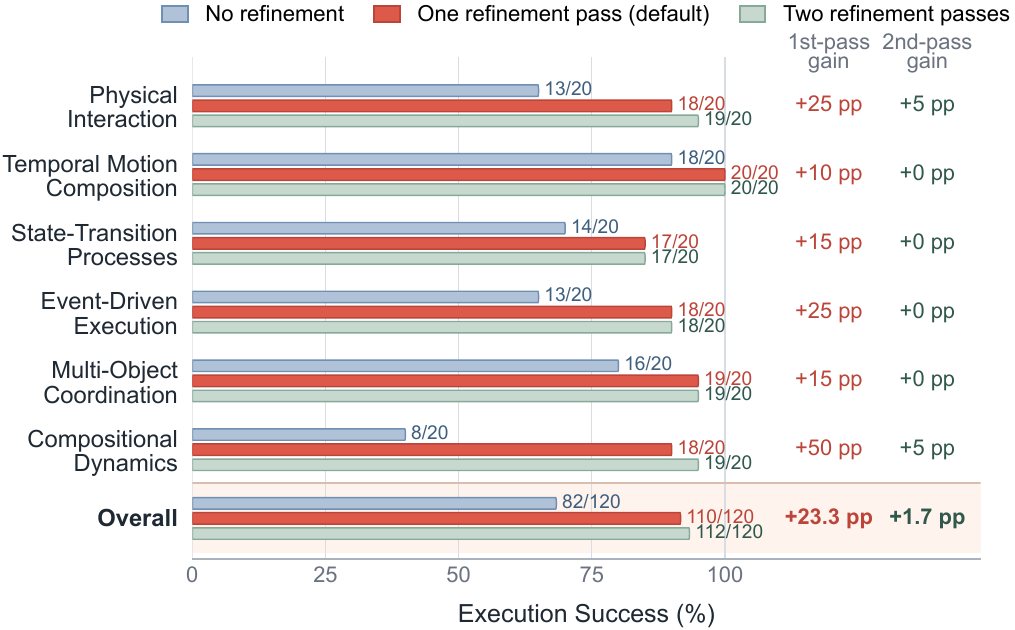}
    \caption{
    Category-level execution success with zero, one, and two trace-guided
    refinement passes. First-pass gains are measured relative to no
    refinement, while second-pass gains are incremental over the first
    pass. One refinement pass repairs 28 scenes and produces most of the
    overall improvement, whereas the second pass repairs only two
    additional scenes.
}
    \label{fig:refinement_analysis}
\end{figure}

The main experiments use one trace-guided refinement pass. To analyze
its source of improvement and whether additional passes remain
beneficial, we compare execution success with zero, one, and two
refinement passes across the six capability categories. The second pass
is applied only to the ten scenes that remain unsuccessful after the
first. As shown in Figure~\ref{fig:refinement_analysis}, one pass
increases execution success from 82/120 (68.3\%) to 110/120 (91.7\%),
an absolute gain of 23.3 percentage points. The second pass further
improves it to 112/120 (93.3\%), but adds only 1.7 percentage points.
Thus, the first pass repairs 28 of the 30 scenes recovered across both
passes.

The substantial first-pass gain mainly comes from correcting localized
execution-semantic errors in otherwise largely valid SEPs. As shown in
Table~\ref{tab:ablation}, refinement leaves compilation rate and object
alignment unchanged at 120/120 and 1.000, respectively, while
increasing rule alignment from 0.911 to 0.958. Initial failures often
involve a missing event trigger, an incomplete state transition, an
incorrectly activated behavior, or an unmet terminal condition. The
execution trace identifies where the realized evolution diverges from
the intended executable specification, enabling targeted revision of
the corresponding event rule, state transition, or controller without
reconstructing the scene. Since execution success requires all
executable requirements to be satisfied, correcting only a few residual
errors can convert a largely correct scene into a fully successful one.

The category-level results show that Compositional Dynamics is both the
largest source of initial failures and the category that benefits most
from the first pass, improving from 8/20 to 18/20, a
50 percentage-point gain. These scenes combine multiple events, state
transitions, physical interactions, and terminal conditions into
dependent execution chains. They also contain larger rule sets that
must be satisfied jointly. An error in any intermediate trigger,
transition, or physical response can therefore invalidate the complete
scene even when the remaining subprocesses execute correctly.
Trace-guided refinement is particularly effective in this setting
because the structured trace localizes the broken dependency while
preserving correctly executed portions of the SEP.

Physical Interaction and Event-Driven Execution both improve from
13/20 to 18/20, reflecting corrections at the interface between
physical observations and semantic event activation. State-Transition
Processes and Multi-Object Coordination each gain three successful
scenes, whereas Temporal Motion Composition improves only from 18/20
to 20/20 because its initial success rate is already high. By contrast,
the second pass repairs only one additional Physical Interaction scene
and one Compositional Dynamics scene, with no improvement in the other
four categories. In Compositional Dynamics, the first pass already
resolves ten of the twelve initial failures, while the second repairs
only one more. This rapid saturation shows that one pass captures
93.3\% of the repairs observed across two passes. We therefore adopt
one refinement pass as the default configuration, balancing execution
reliability and inference cost.

\section{Representative Scene Evolution Program}
\label{app:sep_example}

To illustrate how SceneFabric represents and executes dynamic scene
evolution, we provide a representative Scene Evolution Program (SEP).
The example contains a ball placed on an inclined ramp and a cabinet
with an initially open door. Under gravity, the ball rolls down the
ramp and contacts the door. The contact event activates a kinematic
closing process, causing the door to transition from \texttt{OPEN}
through \texttt{CLOSING} to \texttt{CLOSED}. Visual details unrelated
to the scene evolution are omitted from the listing for clarity.

The ball motion is governed by MuJoCo physics, while the resulting
door-state transition is
\[
\texttt{OPEN}
\xrightarrow{\textsc{Contact}(\texttt{ball},\texttt{door})}
\texttt{CLOSING}
\rightarrow
\texttt{CLOSED}.
\]
This compact chain connects a physics-generated interaction to an
explicit semantic process.

\subsection{Core SEP Implementation}

Listing~\ref{lst:sep_example} presents the core SEP implementation.
The scene comprises a static ground and ramp, a dynamic ball, and a
cabinet with a kinematically controlled door. The ball motion is
determined by MuJoCo rigid-body dynamics rather than predefined
keyframes or trajectories.

The cabinet door is represented as a kinematically controlled panel
whose local origin lies on its hinge edge. It maintains the persistent
semantic state
\[
z_{\mathrm{door}}
\in
\{\texttt{OPEN},\texttt{CLOSING},\texttt{CLOSED}\}.
\]
While the door is in \texttt{OPEN}, the runtime monitors physical
contacts reported by the backend. A newly established contact between
the ball and the door is lifted into the semantic event
\[
\textsc{Contact}(\texttt{ball},\texttt{door}),
\]
which changes the door state to \texttt{CLOSING} and activates its
closing controller. Proximity alone does not trigger the transition.

During \texttt{CLOSING}, the controller rotates the door toward its
closed orientation. Once the target orientation is reached, the door
state is updated to \texttt{CLOSED}. Although the closing motion is
kinematically controlled, its activation depends on a ball--door
contact generated during physical simulation.

\begin{lstlisting}[
    language=Python,
    caption={Abridged SEP in which physical contact with a named door
    part triggers the cabinet's closing process.},
    label={lst:sep_example},
    basicstyle=\ttfamily\scriptsize,
    breaklines=true,
    columns=fullflexible,
    keepspaces=true
]
import math
from scene_dsl import *

# Ground, ramp, reusable visual shapes, and geometric
# placement constants are omitted for clarity.
DOOR_HINGE = (0.42, -0.40, 0.95)
DOOR_OPEN_YAW = math.radians(32.0)
DOOR_CLOSED_YAW = math.radians(90.0)
CLOSE_DURATION = 0.7


@define_shape("cabinet_shape")
def cabinet_shape():
    frame = call("cabinet_frame_shape")

    hx, hy, hz = DOOR_HINGE
    door = transform(
        translate((0.0, 0.0, 0.0)),
        transform(
            translate((hx + 0.40, hy, hz)),
            box(
                scale=(0.80, 0.05, 1.60),
                color=(0.36, 0.52, 0.82),
            ),
        ),
        name="door",
    )
    return concat(frame, door)


def cabinet_logic(state: BodyState, world: WorldState):
    door = state.children.get("door")
    if door is None:
        return

    door.pivot = DOOR_HINGE
    ds = state.discrete_state
    status = ds.setdefault("door_status", "OPEN")

    if status == "OPEN":
        door.rot_rpy = (0.0, 0.0, DOOR_OPEN_YAW)

        contacted = (
            contact_begin(door, "ball")
            or contact_persisted(door, "ball")
        )
        if contacted:
            ds["door_status"] = "CLOSING"
            ds["close_start"] = float(state.time)

    elif status == "CLOSING":
        elapsed = float(state.time) - float(ds["close_start"])
        progress = max(
            0.0,
            min(1.0, elapsed / CLOSE_DURATION),
        )

        yaw = (
            DOOR_OPEN_YAW
            + progress
            * (DOOR_CLOSED_YAW - DOOR_OPEN_YAW)
        )
        door.rot_rpy = (0.0, 0.0, yaw)

        if progress >= 1.0:
            door.rot_rpy = (
                0.0,
                0.0,
                DOOR_CLOSED_YAW,
            )
            ds["door_status"] = "CLOSED"

    else:
        door.rot_rpy = (
            0.0,
            0.0,
            DOOR_CLOSED_YAW,
        )


@define_object("ball")
def ball():
    return ObjectDef(
        id="ball",
        shape=call("ball_shape"),
        init=Init(position=BALL_START, mass=0.8),
        physics=PhysicsProps(
            dynamic=True,
            friction=0.35,
            restitution=0.40,
            collider={"type": "sphere"},
        ),
    )


@define_object("cabinet")
def cabinet():
    return ObjectDef(
        id="cabinet",
        shape=call("cabinet_shape"),
        init=Init(position=CABINET_POSITION),
        physics=PhysicsProps(dynamic=False),
        logic=cabinet_logic,
    )


world_def = WorldDef(
    objects=[
        call_object("ground"),
        call_object("ramp"),
        call_object("ball"),
        call_object("cabinet"),
    ],
    rules=[Gravity(g=-9.8, axis="z")],
)

run_mujoco_trace(
    world_def,
    seconds=5.0,
    fps=60,
    out_dir="./output",
)
\end{lstlisting}

The implementation separates physical and semantic ownership. MuJoCo
determines the continuous state of the ball, including its position,
velocity, rolling motion, and collision response, while the logic layer
maintains the persistent door state and its kinematic controller. Once
the backend reports a ball--door contact, the door transitions from
\texttt{OPEN} to \texttt{CLOSING}, and the controller moves the named
door part toward \texttt{CLOSED}.


\end{document}